\documentclass[11pt,a4paper]{article}
\usepackage[T1]{fontenc}
\usepackage{amsmath,amssymb,amsthm,mathpazo}
\usepackage[scaled=.91]{helvet}
\usepackage[margin=28mm,top=28mm,bottom=28mm,headheight=15pt,headsep=13pt]{geometry}
\usepackage{microtype,booktabs,tikz,placeins,needspace,fancyhdr}
\usepackage[authoryear,round]{natbib}
\usepackage{caption}
\usepackage{hyperref}
\definecolor{link}{HTML}{005E65}
\definecolor{running}{HTML}{414D55}
\hypersetup{colorlinks=true,linkcolor=link,citecolor=link,urlcolor=link,
  pdftitle={When Does Noise Make Optimal Planning Easier?},
  pdfauthor={Denis Belomestny},
  pdfsubject={Query complexity of discounted Markov decision processes},
  pdfkeywords={Bellman equation, Markov decision process, generative model, query complexity},
  bookmarksnumbered=true}
\newtheorem{theorem}{Theorem}
\definecolor{accent}{HTML}{006660}
\definecolor{muted}{HTML}{4B6070}
\definecolor{linecol}{HTML}{A9BFBB}
\definecolor{focus}{HTML}{B0401F}
\newcommand{\E}{\mathbb E}
\newcommand{\Prob}{\mathbb P}
\newcommand{\B}{\mathcal B}
\newtheorem{lemma}{Lemma}
\newtheorem{corollary}{Corollary}

\newcommand{\norm}[1]{\lVert #1\rVert_\infty}
\newcommand{\Act}{\mathcal A}
\newcommand{\kl}{\mathrm{kl}}
\newcommand{\ceil}[1]{\left\lceil #1\right\rceil}
\newcommand{\floor}[1]{\left\lfloor #1\right\rfloor}
\newcommand{\TV}{\mathrm{TV}}
\newcommand{\tvd}[1]{\lVert #1\rVert_{\TV}}
\newcommand{\clip}{\operatorname{clip}}
\newcommand{\pmix}{p_{\mathrm{mix}}}
\newcommand{\pdet}{p_{\mathrm{det}}}
\newcommand{\pTV}{p_{\mathrm{TV}}}
\newcommand{\Dclass}{\mathcal D}
\newcommand{\Tclass}{\mathcal T}
\newcommand{\Mclass}{\mathcal M}
\newcommand{\Wclass}{\mathcal W}
\newcommand{\HH}{\mathcal H}
\newcommand{\ind}{\mathbf 1}
\newcommand{\qnorm}[1]{\lVert#1\rVert_{L^q}}
\newcommand{\mainmark}[1]{\phantomsection\addcontentsline{toc}{subsection}{#1}}
\title{\LARGE\bfseries When Does Noise Make Optimal Planning Easier?}
\author{Denis Belomestny\\[5pt]
  \small Faculty of Mathematics, University of Duisburg-Essen\\
  \small 45127 Essen, Germany\\[3pt]
  \small\href{mailto:denis.belomestny@uni-due.de}{denis.belomestny@uni-due.de}
  \enspace\textperiodcentered\enspace
  \href{https://denbel.github.io/}{\small denbel.github.io}}
\date{}

\begin{document}
\maketitle

\begin{abstract}
We investigate the minimax number of simulator calls required to estimate the optimal discounted return from a given state in a Markov decision process, assuming known Lipschitz-continuous reward functions and Wasserstein non-expanding transition dynamics. We show that an arbitrarily weak, common modulus of continuity (with respect to the total variation distance) is sufficient to achieve a Monte Carlo accuracy exponent of 2-independent of the state dimension, the number of actions, and the discount factor. Notably, no differentiability of the transition laws is required.
A single ``moving atom'' in the transition distribution can fundamentally alter this result. For transitions consisting of a moving atom (with probability mass bounded below by a positive constant and above by \(B\)) and an atomless remainder, we determine the exact minimax accuracy exponent. If both components exhibit smoothness \(s\), the exponent is given by
\[
2+\frac{\big(\log A-2\log(1/(\gamma B))\big)_+}
{(s/d)\log A+\log(1/(\gamma B))},
\]
where \(d\) is the state dimension, \(A\) is the number of actions, and \(\gamma\) is the discount factor. This reveals a sharp phase transition at \(A(\gamma B)^2=1\). Above this threshold, the additional term (beyond the Monte Carlo exponent) decreases as \(1/s\). In the case of purely deterministic transitions, by contrast, the exact exponent approaches zero as the smoothness increases. These results demonstrate that a mixture of deterministic and stochastic transitions can be significantly more difficult to learn than either component in isolation. Furthermore, for general Wasserstein non-expansive transitions, we derive non-asymptotic bounds with exponents on the order of \(\min\{d, H\log A\}\), where \(H=(1-\gamma)^{-1}\). All lower bounds also apply to randomized, adaptive algorithms that are permitted to use arbitrary simulator queries as well as random stopping times.


\end{abstract}

\section{Introduction}

To estimate the expected value of a bounded random variable with an accuracy of \(\eta\), one requires, in the worst case, a number of independent samples on the order of \(\eta^{-2}\). How much more demanding is it to estimate the \emph{optimal} return when each new observation influences the decisions yet to be made?

For a broad class of simulators, the answer is: surprisingly little. Suppose that the distributions of the next state, given two similar inputs, are close to one another in terms of total variation distance, with a bound that holds across all models. Regardless of how slowly this bound converges to zero, the number of calls required for a given starting state is on the order of \(\eta^{-2+o(1)}\). The exponent remains two, even in high-dimensional spaces and with discount factors arbitrarily close to one. The constants, however, can be large.

\subsection{Two simple problems can yield a more complex hybrid}

Consider two actions on a four-dimensional unit cube. Let the discount factor be chosen such that the weight of a return is halved every four decision steps. One simulator provides a point determined by an unknown, non-expanding mapping. Another simulator draws a value from an unknown, atomless distribution that is 1-Lipschitz continuous with respect to the total variation distance. At each transition, a coin is tossed: with probability \(\beta\), the first simulator is used; otherwise, the second is used. The decision-maker observes only the subsequent state.

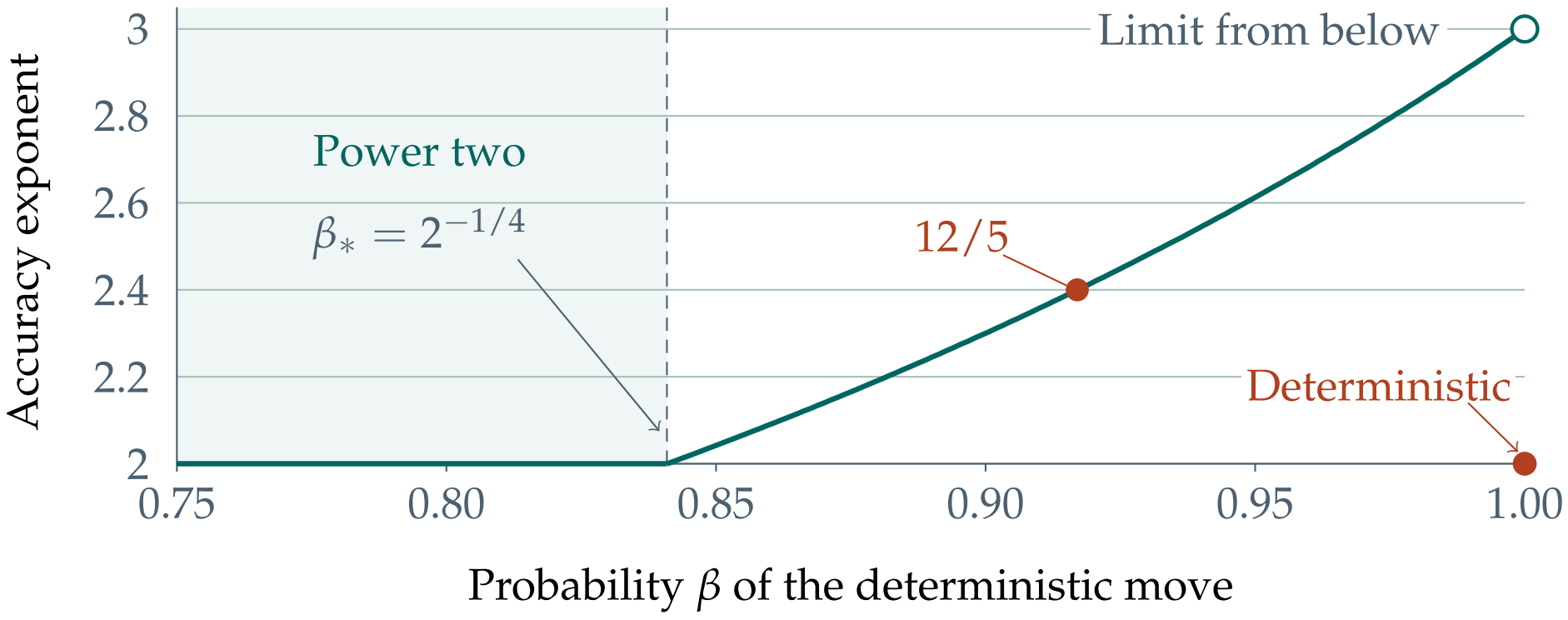
\begin{figure}[htbp]
\centering
\begin{tikzpicture}[x=1.07cm,y=3.45cm,font=\small]
\fill[accent!6] (0,0) rectangle (3.63586,1.05);
\foreach \y/\p in {0/2,.2/2.2,.4/2.4,.6/2.6,.8/2.8,1/3}{
 \draw[linecol,thin] (0,\y)--(10,\y);
 \node[anchor=east,muted] at (-.08,\y) {\p};}
\foreach \b/\p in {0/0.75,2/0.80,4/0.85,6/0.90,8/0.95,10/1.00}{
 \draw[muted] (\b,0)--(\b,-.018);
 \node[below,muted] at (\b,-.015) {\p};}
\draw[muted] (0,1.05)--(0,0)--(10,0);
\draw[muted,densely dashed] (3.63586,0)--(3.63586,1.05);
\node[accent] at (1.80,.72) {Power two};
\node[muted] at (1.80,.53) {\(\beta_*=2^{-1/4}\)};
\draw[muted,->] (2.53,.47)--(3.58,.075);
\draw[accent,very thick] (0,0)--(3.63586,0);
\draw[accent,very thick] plot [domain=.840896415:1,samples=120] ({40*(\x-.75)},{1.5/(.5-ln(\x)/ln(2))-2});
\draw[accent,thick,fill=white] (10,1) circle (2.9pt);
\fill[focus] (6.68016,.4) circle (2.6pt);
\node[anchor=east,focus] at (6.3,.52) {\(12/5\)};
\draw[focus,thin] (6.13,.48)--(6.6,.41);
\fill[focus] (10,0) circle (2.7pt);
\node[focus,anchor=east,fill=white,inner sep=1pt] at (9.94,.18) {Deterministic};
\draw[focus,->] (9.58,.14)--(9.95,.027);
\node[anchor=east,muted,fill=white,inner sep=1.5pt] at (9.43,1) {Limit from below};
\node[rotate=90] at (-1.10,.51) {Accuracy exponent};
\node at (5,-.29) {Probability \(\beta\) of the deterministic move};
\end{tikzpicture}
\caption{A fixed, known mixing probability. Here \(d=4\), \(A=2\), \(\gamma=2^{-1/4}\) and both components have order one. The curve stays at two for all \(\beta\le2^{-1/4}\), including the omitted interval below \(0.75\). As \(\beta\) increases to one the exponent approaches three. At one the simulator is deterministic and the exponent drops to two.}
\label{fig:phase}
\end{figure}

At both extremes, the exponent for the accuracy in the worst case is two. However, for a fixed value of \(\beta=2^{-1/8}\), the resulting exponent is \(12/5\). Figure~\ref{fig:phase} illustrates what occurs between these two extreme cases. These exponents describe the level of difficulty involved in estimating the optimal yield for the classes in question-even when the yields are provided as known affine functions.

A low level of noise can complicate planning, whereas a higher level of noise can actually make it easier. This distinction arises from two different types of tasks: in a deterministic step, an agent can reach a specific location by choosing a sequence of actions. However, if observations at that location are noisy, it may be difficult to assess whether the chosen sequence of actions was worthwhile. Combining these two aspects requires both searching for suitable locations and performing repeated observations at the relevant locations.

\subsection{Why a weak continuity condition suffices}

The key to the exponent of two lies in how \emph{errors} in the continuation value propagate. A table of conditional expected values for a finite number of states is generally too coarse to yield the desired result. We use this table as a starting point and estimate the difference between the expected value for a given state and the value associated with the nearest state in the table. When two probability distributions are close to each other in terms of total variation distance, this difference is relatively insensitive to errors in the continuation value. Each subsequent recursive step reduces the influence of these errors by a small factor. As accuracy increases, this factor can be made to approach zero, while the table itself remains compact.

The presence of a point mass at a variable location prevents this argument from being applied directly to the entire distribution; specifically, any two distinct point masses always have the same total variation distance, regardless of how close their respective locations are. Therefore, we track the location explicitly and apply the table-based argument to the remaining measure. This separation leads to the threshold described in the abstract model and provides a unified algorithm for both stochastic models.

\FloatBarrier

\subsection{Relation to earlier work}

For a model with \(m\) states, \(A\) actions, and an effective horizon \(H=(1-\gamma)^{-1}\), the benchmark for achieving a uniform absolute accuracy \(\varepsilon\) is \(mA H^3/\varepsilon^2\) simulator calls (up to logarithmic factors). \citet{azar} established this rate for optimal action values. Variance reduction techniques \citep{sidford} and planning within an empirical model \citep{agarwal,li,zurek25} achieve the same polynomial dependence when learning a policy. A lower bound proportional to \(m\) for simultaneous estimation is not particularly meaningful when considering only a single starting state.

Local planning can avoid a direct dependence on the number of states \citep{kearns,grill}, though this may necessitate an extensive search over the action space. For fixed action sequences, \citet{olop} demonstrate that the rate changes when \(A\gamma^2=1\); in this scenario, decisions can be made in response to observations. The threshold then depends on \(\gamma\beta\), with the smoothness of the function determining the additional exponent. Corollary~\ref{cor:noise} outlines the conditions under which noise can improve deterministic planning.

In continuous spaces, grid structures allow for the reuse of simulations across different states \citep{chow,mesh}. Furthermore, smoothness properties enhance the guarantees for learning a policy over an entire state space \citep{maran}. For a single state, it can be shown that the spatial complexity-typically incurred when estimating a smooth conditional expectation-can be eliminated from the exponent entirely. This approach requires neither density estimation nor coupled sampling for different input values. \citet[Theorem~1.1(ii)]{beck} have proven a polynomial complexity bound for discounted Bellman equations. However, their theorem leaves open which exponent applies to the inverse of the precision and how this exponent depends on \(\gamma\). We adopt their approach of multi-level differences, but choose the estimation precision independently of the recursion depth. Section~\ref{sec:general} explains the resulting savings in terms of the dependence on the horizon. For the case of two actions, \citet{bel} have demonstrated a complexity on the order of the logarithm of the costs, under the assumption of a Wasserstein non-expansion property. We extend this comparison to arbitrary finite action sets. Our main result determines the \emph{exact} exponents for the three aforementioned classes of transitions.

\section{The planning problem and the main result}\label{sec:model}

\subsection{One value and the cost of estimating it}

Let \(d, A \ge 2\) be integers, \(S=[0,1]^d\) the state space, \(\Act=\{0,\ldots,A-1\}\) the set of actions, and \(1/2 \le \gamma < 1\) the discount factor. We define \(H=(1-\gamma)^{-1}\). In a state \(x\), an action \(a\) yields a known reward \(r_a(x) \in [0,1]\) and leads to a subsequent state according to an unknown distribution \(P_a(x,\cdot)\). All kernels and functions are Borel-measurable. For vectors, \(\norm{\cdot}\) denotes the maximum norm, and for functions, the supremum norm. The \(W_1\) distance between two distributions is defined as the infimum of \(\E\norm{X-Y}\) over all joint distributions having the corresponding marginal distributions. The class \(\Wclass\) under consideration satisfies the following condition for all \(a, x, y\):
\begin{equation}\label{eq:geometry}
|r_a(x)-r_a(y)|\le\norm{x-y},\qquad
W_1(P_a(x,\cdot),P_a(y,\cdot))\le\norm{x-y}.
\end{equation}

We denote by \(X_t\) and \(a_t\) the state and the action at time \(t\), respectively. A policy \(\pi\) may utilize all observations available up to the respective decision time and may also be randomized. Let \(\E_x^\pi\) denote the expected value when starting in state \(x\) and following policy \(\pi\); then the optimal return and its normalized counterpart are given by:
\[
V^*(x)=\sup_\pi \E_x^\pi\left [\sum_{t=0}^\infty\gamma^t r_{a_t}(X_t)\right],
\qquad U(x)=V^*(x)/H\in[0,1].
\]
Defining \(P_a f(x)=\int f(y)P_a(x,dy)\), the Bellman principle \citep{bellman} yields:
\begin{equation}\label{eq:bell}
U=\B U,\qquad
(\B f)(x)=\max_{a\in\Act}\{r_a(x)/H+\gamma P_a f(x)\}.
\end{equation}
The subsequent action may depend on the successor state, which places the next maximization step inside the expectation for the current time step. In fact, backward induction-represented as \(\B^t 0\) for \(t\) decision steps-determines the sequence, with ties resolved according to a fixed labeling scheme. The remaining return, expressed in normalized units, is bounded by \(\gamma^t\). Since the operator \(\B\) acts as a contraction with factor \(\gamma\) under the uniform metric, its limit is the unique bounded fixed point of \(\B\). The coupling in \eqref{eq:geometry} demonstrates that \(\B\) preserves the 1-Lipschitz property, given that \(1/H+\gamma=1\). Consequently, \(U\) is 1-Lipschitz continuous.

For any given state-action pair, a call to the simulator returns an exact successor state-even for a state that might otherwise be unreachable. Based on the query and the preceding history, the response consists of a new sample drawn from the underlying distribution. This is the only way to access the transitions. The algorithm is aware of the bounds of the model class. It may determine its queries, the point at which to terminate, and its final output-all in a measurable fashion-based on the entire history and a private random seed.

\emph{Each query incurs a cost of one unit.} The number of queries \(\tau\) made before termination corresponds to the cost of a single run and may be a random stopping time. Evaluating returns, performing calculations, and storing data are cost-free. Let \(\eta = \varepsilon/H\) be a tolerance threshold; let \(\mathcal{Q}_\eta(\mathcal{C})\) denote the set of all algorithms that terminate almost surely and, for any model in a class \(\mathcal{C}\), estimate the value \(U(0)\) with an accuracy of \(\eta\) (i.e., within an error of \(\eta\)) with a probability of at least \(2/3\). For an algorithm \(Q\), we denote its cost by \(\tau_Q\). By taking the expectation over both sources of randomness under a given model \(M\), we define the expected minimax cost as follows:
\begin{equation}\label{eq:cost}
N_{\mathcal{C}}(\eta)
=\inf_{Q\in\mathcal{Q}_\eta(\mathcal{C})}
\sup_{M\in\mathcal{C}}\mathbb{E}_M[\tau_Q].
\end{equation}
This is equivalent to the cost required to achieve an absolute accuracy of \(\varepsilon\) with respect to \(V^*(0)\). All logarithms are natural logarithms unless otherwise specified. We write \(v_+ = \max\{v, 0\}\).

\subsection{What is smooth?}\label{sec:classes}

The three classes listed below are subclasses of \(\Wclass\). Their parameters are identical for all models at every level of precision. For a finite signed measure \(\nu\), we use the convention
\[
\tvd{\nu}=\sup_{\norm f\le1}|\nu f|,\qquad
\nu f=\int f\,d\nu ,
\]
where the test functions are Borel-measurable functions. In the case of densities, this corresponds to the \(L^1\) distance.

\paragraph{Continuity of the total probability measure.}
We assume a known, non-decreasing function \(\omega:[0,1]\to[0,\infty)\) such that \(\omega(0)=0\) and \(\omega(u)\to0\) as \(u\downarrow0\). The class \(\Tclass(\omega)\) requires
\begin{equation}\label{eq:tv}
\tvd{P_a(x,\cdot)-P_a(y,\cdot)}\le\omega(\norm{x-y})
\quad\text{for all }a,x,y.
\end{equation}
This allows for atoms at fixed locations as well as an arbitrarily slow decay-an example of this is \(\omega(u)=1/\log(e/u)\) for \(u>0\). No density is assumed. \paragraph{Smoothness of locations and measures.}
For a real order \(s\ge1\), we set \(m=\lceil s\rceil-1\) and \(\alpha=s-m\in(0,1]\). For a multi-index \(j\) consisting of non-negative integers, let \(|j|\) denote the sum of its components and \(\partial^j\) the corresponding partial derivative, with the convention that \(\partial^0 f=f\). We define the set \(\HH^s(M)\) by
\begin{equation}\label{eq:holder}
\max_{|j|\le m}\norm{\partial^j f}\le M,\qquad
\max_{|j|=m}\sup_{x\ne y}
\frac{|\partial^j f(x)-\partial^j f(y)|}{\norm{x-y}^\alpha}\le M.
\end{equation}
Derivatives up to order \(m\) must exist in the interior and be continuously extendable to the entire cube. An order of one corresponds to Lipschitz continuity, while an order of two requires the first derivatives to be Lipschitz continuous. These conditions are applied component-wise to a mapping \(F\). A sub-probability kernel \(\mu\) is of order \(s\) with radius \(M\) if, for \emph{every} test function \(f\) with \(\norm f\le1\), the function \(x\mapsto\mu(x,\cdot)f\) belongs to the set \(\HH^s(M)\). For an order of one, the bound on the increment corresponds precisely to Lipschitz continuity with respect to the total variation norm. This uniformity across all test functions allows for an extension that can be computed from data-even when the data is initially available only as a discontinuous table.

\paragraph{A movable atom.}
We choose \(M_F, M_\mu \ge 1\) and \(0 < \beta_{\min} < B \le 1\). In the class \(\Mclass_s(\beta_{\min}, B; M_F, M_\mu)\), every action takes the form
\begin{equation}\label{eq:mix}
P_a(x, \cdot) = \beta_a(x)\delta_{F_a(x)} + \mu_a(x, \cdot),
\qquad \beta_{\min} \le \beta_a(x) \le B.
\end{equation}
Here, \(\delta_y\) denotes the Dirac measure at \(y\). Each mapping \(F_a: S \to S\) is non-expansive, has order \(s\), and radius \(M_F\). The non-negative measure \(\mu_a(x, \cdot)\) is atomless, has total mass \(1 - \beta_a(x)\), and functions as a kernel of order \(s\) with radius \(M_\mu\). Testing against the constant function 1 also controls the total mass. If the weight is a fixed value \(\beta < 1\), then \(\mu_a = (1 - \beta)Q_a\) for some atomless probability kernel \(Q_a\). The simulator does not provide component labels.

\paragraph{A deterministic successor.}
In \(\Dclass_s(M_F)\), we have \(P_a(x, \cdot) = \delta_{F_a(x)}\), where the same conditions as above apply to the mappings. If \(F_a(x) \ne F_a(y)\), the distance between the two point masses in the total variation norm is 2. This explains why even a smooth mapping might fail to satisfy condition \eqref{eq:tv}.

\subsection{Accuracy exponents}\label{sec:result}

We consider the Limit \(\eta\downarrow0\), where \(d, A, \gamma\), as well as all other parameters of the respective class, are assumed to be fixed. In particular, the entire modulus \(\omega\) is fixed. For the number of queries in \eqref{eq:cost}, we define:
\[
\begin{aligned}
\pTV &:=\lim_{\eta\downarrow0}
\frac{\log N_{\Tclass(\omega)}(\eta)}{\log(1/\eta)},\\[4pt]
\pmix(B,s) &:=\lim_{\eta\downarrow0}
\frac{\log N_{\Mclass_s(\beta_{\min},B;M_F,M_\mu)}(\eta)}{\log(1/\eta)},\\[4pt]
\pdet(s) &:=\lim_{\eta\downarrow0}
\frac{\log N_{\Dclass_s(M_F)}(\eta)}{\log(1/\eta)} .
\end{aligned}
\]
Thus, an exponent \(p\) implies \(N(\eta)=\eta^{-p+o(1)}\). We set \(g_B=\log(1/(\gamma B))\) and \(g=g_1\). The value \(g_B\) accounts for both the discounting and the probability of following the deterministic part of the law.

\Needspace{17\baselineskip}
\mainmark{Theorem 1}
\begin{theorem}\label{thm:main}
All three limits exist. For any common modulus in \eqref{eq:tv}, we have:
\[
\pTV=2.
\]
For a moving atom, as described in \eqref{eq:mix}, as well as for deterministic laws, the following hold:
\begin{equation}\label{eq:powers}
\displaystyle\pmix(B,s)=
2+\frac{(\log A-2g_B)_+}{(s/d)\log A+g_B},\qquad
\pdet(s)=\frac{\log A}{(s/d)\log A+g}.
\end{equation}
The formula for the mixed case remains valid even if the mass is specified as \(B<1\) everywhere. The exponents remain unchanged if an affine structure is assumed for the payoffs. The lower bounds apply to all randomized adaptive algorithms, allowing for arbitrary simulator queries and random stopping times.
\end{theorem}

The value exceeding 2 is positive if and only if \(A(\gamma B)^2>1\). The reason for the square is statistical in nature. After \(t\) decisions, there can be \(A^t\) relevant positions. Along a path of deterministic movements, the weight of a local gain is at most \((\gamma B)^t\). The number of samples required to detect a small change in a probability scales with the square of the reciprocal of that change. Consequently, each additional decision multiplies the number of positions by \(A\), while the sampling effort per position-given a fixed target accuracy-is multiplied by \((\gamma B)^2\). For \(B=1\), the mixed class allows for probabilities that can be arbitrarily close to 1 from below. If one enforces that the probability be exactly 1, one obtains the deterministic class. In Figure~\ref{fig:phase}, substituting into \eqref{eq:powers} yields:
\[
\pmix(\beta,1)=\max\left\{2,\frac{3/2}{1/2-\log_2\beta}\right\},
\quad 0<\beta<1,\qquad \pdet(1)=2 .
\] This comparison holds consistently for the same component classes. We can restrict \(Q_a\) such that the distribution is atomless and 1-Lipschitz continuous with respect to the total variation norm. The alternatives considered in Section~\ref{sec:lower} satisfy this restriction, as does the example that yields an exponent of two for the purely random component.

To illustrate the dependence on smoothness more simply: from \(g_B\ge g\ge 1/H\), it follows that
\begin{equation}\label{eq:limit}
\displaystyle
2\ \le\ \pmix(B,s)\ \le\ 2+\min\left\{\frac ds,H\log A\right\}
\ \xrightarrow[s\to\infty]{}\ 2 .
\end{equation}
More precisely, \(s(\pmix(B,s)-2)\to d(1-2g_B/\log A)_+\), while \(s\pdet(s)\to d\). In these comparisons, the limit is first taken with respect to the accuracy. The constants in the cost function may depend on \(s\) and the dimension. If the mixed class satisfies fixed bounds for every order simultaneously, then \eqref{eq:limit} yields an upper exponent of two-even if the radii grow with the order. The lower bound remains valid, as the constant perturbation in Section~\ref{sec:lower} is based on affine mappings and state-independent remainder terms.

\section{How to attain the exponents}\label{sec:upper}

The upper bound in the context of continuity with respect to the total variation distance relies on a single observation. A coarse table can shorten a recursion, even if the entries in the table are, in themselves, only an imprecise approximation. We first develop this argument and then add a term for the deterministic successor, ensuring that the same proof also covers the mixed case.

Throughout this section, constants may depend on fixed model parameters as well as on predetermined algorithmic choices. We set \(z=\log(1/\eta)\) and choose \(\eta\) to be sufficiently small.

\subsection{What the Simulator Reveals}\label{sec:reveal}

For the total variation distance, we use the entire distribution as the measure \(\mu_a=P_a\). We set \(\beta_a=0\) and omit the atom term from all subsequent formulas. For a bounded function \(v\), a new successor \(X\), given \((x,a)\), provides an unbiased estimate \(v(X)\) for \(\mu_a v(x)\). We begin with the approximation \(f=0\) for \(U\), where the uniform error is at most \(h=1\).

In the mixed case, we must first identify the portion of the distribution that can be estimated in this manner. Consider a fixed pair \((x,a)\); we wait for the first successor that has already appeared previously. The atomless draws will, almost surely, neither coincide with one another nor with the atom. Consequently, this repeated observation yields exactly \(F_a(x)\), at an expected cost of \(2/\beta_a(x) \le 2/\beta_{\min}\). For a new successor \(X\), we define \(I=\ind_{\{X\ne F_a(x)\}}\). For any fixed bounded function \(v\), the following holds:
\begin{equation}\label{eq:ind}
\E[I v(X)]=\mu_a v(x),\qquad \E[1-I]=\beta_a(x).
\end{equation}
This step is based on exact observations. Rounding these values could lead to erroneous repetitions. For the class defined by the total variation distance, the same identities apply with \(I=1\). Exclusively for the mixed class, we employ an auxiliary function \(f:S\to[0,1]\), which can be evaluated without any additional queries. In Section~\ref{sec:approx}, this function is constructed for \(0<h\le1\) such that \(\log(1/h)=O(z)\), with the following guarantees:
\begin{equation}\label{eq:prelim}
\Prob\{\norm{f-U}\le h\}\ge 11/12,\qquad
\E[\text{number of calls}]=O(z^2 h^{-2-d/s}).
\end{equation}
For the error analysis, we consider a successful realization of this function. The cost bounds hold even in the event of a failure.

\subsection{A table of means and a short recursion}\label{sec:table}

Consider a grid \(\mathcal{I}\) consisting of \(O(z^d)\) points, such that every state \(x\) is at a distance of at most \(1/z\) from a nearest grid point \(i(x)\). A fixed rule ensures that this assignment is unique. We decompose the expression as follows:
\[
\mu_a v(x) = \mu_a v(i(x)) + D_a(x)v, \qquad
D_a(x) = \mu_a(x, \cdot) - \mu_a(i(x), \cdot).
\]
We choose a known positive bound \(\delta \to 0\) for the total variation norm \(\|D_a(x)\|_{TV}\). In the case of total variation, we can use \(1/z + \omega(1/z)\), while in the mixed case-following \eqref{eq:holder}-we use the expression \((1 + dM_\mu)/z\). In particular, the following holds:
\begin{equation}\label{eq:key}
|D_a(x)(v - v')| \le \delta \|v - v'\|.
\end{equation}
This small factor scales the error in \(v\). Simply neglecting the difference would, in general, lead to an error significantly larger than \(\eta\).

Let \(Q(i, a) \in [0, 1]\) be a table used to approximate \(\mu_a U(i)\). We denote by \(C_x\) the projection onto the interval \([0, 1] \cap [f(x) - h, f(x) + h]\), which contains the value \(U(x)\). For given \(Q\) and \(v\), let \(K_Q(v)\) be the unique bounded solution \(w\) to the equation:
\begin{equation}\label{eq:inner}
w(x)=C_x\left(\max_a\left\{r_a(x)/H+
\gamma\big[\beta_a(x)w(F_a(x))+Q(i(x),a)+D_a(x)v\big]\right\}\right).
\end{equation}
Set \(\lambda=\gamma B\) for the mixed class and \(\lambda=0\) for the class of total variation. The right-hand side acts as a contraction on \(w\) with a factor of at most \(\lambda<1\). Comparing the solutions using \eqref{eq:key} yields
\[
\norm{K_Q(v)-K_Q(v')}\le\chi\norm{v-v'},\qquad
\chi=\frac{\gamma\delta}{1-\lambda}\longrightarrow0 .
\]
For a large \(z\), let \(v_Q\) be the fixed point of \(K_Q\). We set \(v_0=f\) and define \(v_k=K_Q(v_{k-1})\). Only
\begin{equation}\label{eq:innercount}
k_*=\ceil{2z/\log(1/\chi)}=o(z)
\qquad\text{iterations are required to achieve}\qquad
\norm{v_{k_*}-v_Q}\le\eta^2.
\end{equation}
If, for example, \(\omega(r)=1/\log(e/r)\), then \(\chi\) decreases only at a rate of \(1/\log z\). Even in this case, we have \(k_*=O(z/\log\log z)=o(z)\). This allows us to incur a constant multiplicative computational cost for each iteration.

To update the table, we start with $Q_0=0$ and estimate $\mu_a v_{Q_j}(i)$ with a uniform error $e$, where each entry of $Q_{j+1}$ is projected onto the interval $[0,1]$. We define $d_j=\|v_{Q_j}-U\|$. For a given pair $(x,a)$, let $\beta=\beta_a(x)$. Comparing \eqref{eq:inner} for the new fixed point with \eqref{eq:bell}, the error before maximization is bounded by
\[
\gamma\big[(\beta+\delta)d_{j+1}
+(1-\beta+\delta)d_j+e\big],
\]
given that $\mu_a(i(x),S)\le1-\beta+\delta$. For $\rho=(1+\gamma)/2$ and a sufficiently large $z$, we have $\gamma(1+2\delta)\le\rho$. It follows that
\[
d_{j+1}\le\rho\max\{d_j,d_{j+1}\}+\gamma e
\quad\Longrightarrow\quad
d_{j+1}\le\rho d_j+\frac{\gamma e}{1-\rho}.
\]
Thus, $J=\lceil 2z/\log(1/\rho) \rceil$ update steps are sufficient, provided an error of $e=o(\eta)$ is maintained and the final value $v_{Q_J}(0)$ is also estimated with an error of $o(\eta)$. It remains to justify the computational effort required to obtain these estimates.

\subsection{Estimating the differences without enumerating noise histories}\label{sec:est}

A direct simulation of \eqref{eq:inner} could involve initiating a new, equally precise search for each sampled successor state. Instead, we employ a sum of corrections with increasing levels of precision. A large yet fixed factor governs the maximization over the actions, allowing the computational cost per deterministic step to be kept arbitrarily close to \(A\), provided that the search dominates the overall computational effort.

Let \(\lambda < \theta < 1\) be chosen, along with an even integer \(q > d+2\) such that \(\lambda A^{1/q} < \theta\) holds. Furthermore, let two real numbers \(b\) and \(L\) be selected such that
\begin{equation}\label{eq:tuning}
\theta^{-2} < b < L, \qquad A < L.
\end{equation}
Here, the factor \(\theta\) characterizes the reduction in error, \(b\) determines the number of samples, and \(L\) bounds the growth of the computational cost. For a random variable \(Z\), we denote its corresponding norm by \(\qnorm{Z} = (\E|Z|^q)^{1/q}\).

Given a table \(Q\), let \(Y_{k,n}(x)\) serve as an estimate for \(v_k(x)\), where \(n\) indicates the level of precision. We set \(Y_{0,n} = Y_{k,0} = f\). For \(k, n \ge 1\), the right-hand side of \eqref{eq:inner} is evaluated once, with the following substitutions applied prior to the projection:
\begin{enumerate}
\item Determine \(F_a(x)\) for each action. Use \(Y_{k,n-1}(F_a(x))\) for the continuation and calculate the mean over \(\lceil h^{-2}b^n \rceil\) indicators \(1-I\) for the mass fraction. This step is omitted if \(\lambda=0\).
\item For each of the two expected values in \(D_a(x)v_{k-1}\), choose the evaluation point \(y=x\) or \(y=i(x)\), respectively. Determine the corresponding atom if necessary.
Form the sum of independent sample means from the lines below, using new samples \(X\sim P_a(y,\cdot)\) and the indicator from \eqref{eq:ind} for each copy.
\[
\begin{array}{ll}
\toprule
\text{Sampled quantity}&\text{Number of copies}\\
\midrule
 I f(X) & \ceil{h^{-2}b^n}\\[2pt]
 I\big(Y_{k-1,j}(X)-Y'_{k-1,j-1}(X)\big),\quad 1\le j\le n
       &\ceil{b^{n-j}}\\
\bottomrule
\end{array}
\]
The two members of a difference use the same \(I,X\) and fresh randomness thereafter. Subtract the sum at \(i(x)\) from the sum at \(x\).
\end{enumerate}
Each recursive call reduces \(k+n\). For a table entry, one simply uses a sum of averages-based on the successors \(Y_{k,j}\)-to estimate \(\mu_a v_k(i)\).

The following bound distinguishes between the two sources of growth. For each of the \(o(z)\) iterations in \eqref{eq:innercount}, a constant factor is incurred. The growth in \(n\) requires more precise control.

\begin{lemma}\label{lem:work}
There exists a constant \(C\ge2\), independent of \(h,z,Q,k,n\), such that:
\begin{equation}\label{eq:work}
\sup_x\qnorm{Y_{k,n}(x)-v_k(x)}\le C^k h\theta^n,\qquad
\sup_x\E[\text{calls for }Y_{k,n}(x)]\le C^k h^{-2}L^n .
\end{equation}
The same bound-with \(C^{k+1}\) instead of \(C^k\)-applies to the individual sum used to estimate \(\mu_a v_k(i)\) at level \(n\ge1\). These counts exclude the construction of \(f\) and \(Q\).
\end{lemma}

\begin{proof}
For independent copies of \(Z\), the average of \(m'\) copies has a centered \(L^q\)-norm of at most \(C_q\qnorm{Z}/\sqrt{m'}\). This can be shown by expanding the \(q\)-th moment of the centered sum. Terms with an index that appears only once vanish. The remaining terms contain at most \(q/2\) distinct indices; by grouping identical indices and subsequently choosing their values, it follows that there are at most \(q^q(m')^{q/2}\) such terms. By H\"older's inequality, each of these terms is bounded by \(2^q\mathbb{E}|Z|^q\); thus, \(C_q=2q\) is sufficient. Let \((e_{k,n}, W_{k,n})\) denote the left-hand sides in \eqref{eq:work}. The boundary cases arise from \(\|v_k-f\|\le h\). Proceed by induction, first on \(k\) and then on \(n\). The expected value of a sum of averages simplifies via telescoping to \(\mathbb{E}[IY_{k-1,n}(X)]\); the bias with respect to \(\mu_a v_{k-1}(y)\) is therefore at most \(C^{k-1}h\theta^n\). By subtracting the common target value \(v_{k-1}(X)\) within each difference, its norm can be bounded from above by \(2C^{k-1}h\theta^{j-1}\). The centered norm of the total sum is thus at most
\[
C_q\left(h b^{-n/2}
+2C^{k-1}h\sum_{j=1}^n b^{-(n-j)/2}\theta^{j-1}\right)
\le C' C^{k-1}h\theta^n ,
\]
where the geometric series converges after division by \(\theta^n\), given that \(b^{-1/2}<\theta\). In the same norm, the error in the coefficient estimation is at most \(C_q h b^{-n/2}\). The computed continuations lie within the interval \([0,1]\), meaning that the coefficient error contributes to the total error by at most its absolute value. The error in the successor states enters with an effective weight of \(\gamma\beta_a(x) \le \lambda\). The \(L^q\)-norm of the maximum of \(A\) absolute errors is at most \(A^{1/q}\) times the largest of the individual norms. The projection is non-expansive. Consequently, for constants independent of the induction constant \(C\), the following holds:
\[
e_{k,n} \le \lambda A^{1/q} e_{k,n-1} + C_1 C^{k-1} h \theta^n.
\]
Regarding the computational cost, there are at most \(A\) direct successors at the same level \(k\). The expected cost of reconstructing an atom-even when accounting for the history-remains bounded. By considering both calls in each difference, rounding up the sample counts, and including the newly added successors, we obtain:
\[
W_{k,n} \le A W_{k,n-1} + C_2 C^{k-1} h^{-2} \sum_{j=0}^n b^{n-j} L^j \le A W_{k,n-1} + C_3 C^{k-1} h^{-2} L^n.
\]
In this derivation, the initial terms utilize fractions-specifically \(\lambda A^{1/q}/\theta < 1\) and \(A/L < 1\)-of the targeted bounds. A sufficiently large, fixed constant \(C\) accommodates both remaining terms. The analog calculation for a single sum does not require direct successors and instead utilizes estimates for the index \(k\), which proves the final assertion.
\end{proof}

\subsection{Choosing the accuracy and counting all calls}\label{sec:opt}

Set \(g_\theta=\log(1/\theta)\). In the mixed case, set \(u=(s/d)\log A\). In the case of the total variation distance, set \(u=0\). Choose
\[
t=\ceil{\frac{z}{g_\theta+u}},\qquad h=e^{-ut},\qquad
n=t+\ceil{\sqrt{z(k_*+1)}} .
\]
Then \(h\theta^t\le\eta\) and \(n=t+o(z)\). Since \(k_*=o(z)\), for sufficiently large values, the additional steps satisfy the condition \(g_\theta(n-t)\ge(k_*+1)\log C+2\log z\). Consequently, \(C^{k_*+1}h\theta^n\le\eta/z^2\). Use the index \(k_*\) and the step \(n\) for each table mean value as well as for the final value at zero, drawing new samples conditioned on the previously obtained table values. According to Lemma~\ref{lem:work}, applying Markov's inequality with a tolerance of \(\eta/z\) yields a conditional error probability of at most \(z^{-q}\). There are \(O(z^{d+1})\) estimates. The union bound (Boole?s inequality), combined with \eqref{eq:innercount}, provides a simultaneous accuracy of \(e=\eta/z+\eta^2=o(\eta)\) with a probability that converges to one-provided that the initial success occurs. The table comparison then yields the required accuracy with a probability of at least \(2/3\), assuming \(\eta\) is chosen to be sufficiently small. In the mixed case, we have \(h^{-d/s}=A^t\le L^t\), which ensures that the construction of \(f\) remains within the same budget. All factors that are polynomial in \(z\), as well as all factors of the form \(C^{k_*+1}\), are of the order \(\exp(o(z))\). The total expected cost, accounting for failed runs, is at most
\[
h^{-2} L^t\exp(o(z))
=\exp\left(z\,\frac{2u+\log L}{g_\theta+u}+o(z)\right).
\]
For a fixed \(\theta\), we can choose \(L\) to be arbitrarily close to \(\max\{A,\theta^{-2}\}\) from above, with \(b\) determined according to \eqref{eq:tuning}. If no atom is present, we choose \(\theta<A^{-1/2}\), which yields an upper exponent of two. If an atom is present, we set \(\theta\downarrow\gamma B\). The resulting upper exponent is
\[
\frac{2u+\max\{\log A,2g_B\}}{g_B+u}
=2+\frac{(\log A-2g_B)_+}{g_B+u}.
\]
Any choice of tuning parameters provides a bound for the same minimax exponent. Considering the infimum over these possibilities proves the claimed upper bounds.

Furthermore, there exists a specific choice of parameters that achieves the limiting exponent. We set \(R=\sqrt{z/(k_*+1)}\to\infty\). For large \(z\), we choose \(\theta=1/(2\sqrt A)\) in the case of total variation distance, or \(\theta=\lambda+1/R\) in the mixed case. We choose the smallest even integer \(q\ge d+4+4R\log A\) and set
\[
b=\theta^{-2}+1/R,\qquad L=\max\{A,b\}+1/R .
\]
Indeed, for sufficiently large \(z\), the relation \(A^{1/q}\le 1+1/(2R)\) holds. The four ratios \(\lambda A^{1/q}/\theta\), \(1/(\theta\sqrt b)\), \(b/L\), and \(A/L\), which appear in the proof of Lemma~\ref{lem:work}, are each bounded above by \(1-c/R\) (for a fixed \(c>0\)). Since \(C_q=2q\), the geometric sums as well as the induction for \(C\) require only a polynomial in \(R\). Consequently, \((k_*+1)\log C=o(n-t)\) holds, and the same estimates can be applied. This choice does not require knowledge of the induction constant.

\subsection{Constructing the initial approximation}\label{sec:approx}

A function of order $s$ can be interpolated from $O(u^{-d})$ values with a uniform error of the form $C(u^s+e)$, provided that each observation has an error of at most $e$. To demonstrate this, each axis is divided into $\lceil 1/u \rceil$ equal-sized intervals. Within each cell, a tensor product of $m+1$ equidistant interpolation points per axis is used-including the endpoints for $m \ge 1$, and only the midpoint for $m=0$. Ambiguities at the boundaries are resolved by a fixed ordering. By scaling to a unit cell, it can be shown that the sum of the absolute Lagrange weights is bounded independently of $u$. The Taylor polynomial of total degree $m$ centered at the midpoint is reproduced exactly. Considering the restriction to line segments originating from the midpoint and applying \eqref{eq:holder} yields a remainder term bounded by $Cu^{m+\alpha}$. Applying the bound for the weights to this remainder term, as well as to the errors at the interpolation points, proves the assertion.

\paragraph{The moving atom.}
The mappings are reconstructed on a grid with a mesh size of $c_1 h^{1/s}$. Starting with $f_0=0$, $J=\lceil H\log(2/h) \rceil$ iteration steps are performed. In each step, $\beta_a$ and $\mu_a f_j$ are estimated at every grid point according to \eqref{eq:ind}, using $\lceil Czh^{-2} \rceil$ new samples in each instance. Assuming the preceding steps have been carried out, the probability of failure (given an error of $c_2 h$) can be upper-bounded using Hoeffding's inequality \citep{hoeffding} as $2\exp(-2Cc_2^2 z)$. There are a total of $\exp(O(z))$ such estimates. For sufficiently small, fixed constants $c_1, c_2 > 0$, one can choose a sufficiently large constant $C$ to ensure that all estimates are successful simultaneously-with a probability of at least $11/12$.

Let $\widehat F_a, \widehat\beta_a$, and $L_{j,a}$ be the corresponding interpolants, with the associated positions projected onto $S$. Let \(\clip_{[0,1]}\) denote the projection onto the unit interval. We define
\[
f_{j+1}(x)=\clip_{[0,1]}\max_a
\{r_a(x)/H+\gamma[\widehat\beta_a(x) f_j(\widehat F_a(x))+L_{j,a}(x)]\}.
\]
In the event of success, all three interpolation errors are of the order \(O((c_1^s+c_2)h)\). In particular, this bound applies to \(\mu_a f_j\) for any realized \(f_j\). The localization error is bounded by
\[
|f_j(\widehat F_a(x))-U(F_a(x))|
\le\norm{f_j-U}+\norm{\widehat F_a-F_a}.
\] The two terms containing the error of the previous value are weighted by \(\beta_a(x)\) and \(1-\beta_a(x)\), respectively. Consequently, for sufficiently small \(c_1, c_2\), the following holds:
\(\norm{f_{j+1}-U}\le\gamma\norm{f_j-U}+h/(2H)\).
This proves \eqref{eq:prelim} for \(f=f_J\), with the costs accounted for by counting the nodes, iterations, and samples.

\paragraph{Deterministic transitions.}
Interpolate each mapping onto a grid with mesh size \(u\) and project the result onto \(S\). Let \(\widehat\B\) be the Bellman operator based on these mappings. The 1-Lipschitz property of \(U\) implies \(\norm{\widehat\B U-\B U}\le Cu^s\). Due to the contraction property, \(\widehat\B^J0\) lies at a distance of at most \(C H u^s+\gamma^J\) from \(U\). Choose \(J\) such that \(\gamma^J\le u^s\). This computation requires no further queries.

Now, starting from the initial state, trace all possible sequences of actions over \(t\) decision steps, using the exact mappings. At the terminal nodes, substitute \(\widehat\B^J0\). The error is \(O(\gamma^t u^s)\), and the number of queries is \(O(A^t+u^{-d})\). Equating the costs yields \(u=A^{-t/d}\). Choosing
\[
t=\frac{z}{g+(s/d)\log A}+O(1)
\]
with a sufficiently large additive constant results in an error of at most \(\eta\) at a cost on the order of \(O(\eta^{-\pdet(s)})\), where the exponent is given by \eqref{eq:powers}. This proof is based on the interpolation of the mappings. The optimal value function itself may exhibit kinks-specifically, at points where the optimal action changes.

\section{How many locations must a planner test?}\label{sec:lower}

We prove the lower bounds in Theorem~\ref{thm:main}. The same family of models serves three purposes: an action sequence selects a specific region; a small change within this region breaks ties between different actions; and a randomized choice ensures that this change can only be detected with significant effort. All rewards are affine and known.

\subsection{Testing with a Random Stopping Time}

Consider a reference model and a set of alternative models that share the same rewards. Suppose that each alternative model alters \(U(0)\) by more than \(2\eta\). Let \(T_i\) denote the number of queries in the reference scenario that fall within the region of state-action pairs where alternative model \(i\) can alter an outcome. Since we employ disjoint regions, it holds that \(\sum_i T_i \le \tau\). We denote the expectation and probability under the reference scenario by \(\E_0\) and \(\Prob_0\), respectively. If an expected cost value is infinite, the lower bound follows immediately.

Consider an arbitrary algorithm that satisfies the accuracy guarantee, executed both in the reference scenario and in an alternative model \(i\) using the same private random seed. We couple the responses such that they remain identical until the first query within the respective region occurs. Up to that point, the entire histories-including the decisions to stop-are identical. Since each outcome is correct with a probability of at least \(2/3\), both outcomes are correct with a probability of at least \(1/3\); however, in this case, they must necessarily differ from one another. It follows that: \(\Prob_0(T_i \ge 1) \ge 1/3\).

In the presence of noisy observations, a single visit may yield only limited information. For two probability distributions \(P\) and \(Q\), the relative entropy of \(P\) with respect to \(Q\) is defined as \(\int \log(dP/dQ) \, dP\), provided that \(P\) is absolutely continuous with respect to \(Q\); otherwise, it is \(+\infty\). We denote this value by \(\kl(p,q)\) in the case of Bernoulli distributions with parameters \(p\) and \(q\). If, for each query, the relative entropy of the reference response distribution with respect to the alternative \(i\) is at most \(D_i\), then the following holds:
\begin{equation}\label{eq:short-test}
D_i\,\E_0 T_i\ \ge\ \kl(2/3,1/3)=(\log 2)/3.
\end{equation}
To see this, consider the initial seed and terminate the recording after \(n\) queries, filling in subsequent values as needed. By the chain rule, the relative entropy is at most \(D_i\,\E_0 T_i\), since the algorithm selects the next query based on the history of previous recordings, and the conditional divergence outside the relevant range is zero. We now focus on the event that the process terminates by time \(n\) and produces a result that deviates from the reference value by at most \(\eta\). Under the reference hypothesis, the probability of this event is at least \(2/3\), while under the alternative, it is at most \(1/3\). By applying the data processing inequality and leveraging lower semi-continuity, the inequality \eqref{eq:short-test} is obtained as \(n\to\infty\), analogously to \citet[Lemma~1]{kaufmann}. Both lines of reasoning allow for queries in unreachable states.

\subsection{One family of reference models}

Let \(R\) be the mapping that cyclically shifts the coordinates by one position, and let \(e_1\) be the first standard basis vector. We define
\[
c=A^{-1/d},\qquad b=\frac{1-c}{4(A-1)},\qquad
F_a(x)=cRx+ba e_1 .
\]
These affine mappings map \(S\) onto itself and \(E=[0,1/4]^d\) onto itself. Starting from the origin, a sequence of \(t\ge1\) operations yields the point
\[
b\sum_{j=0}^{t-1} c^j a_{t-1-j}R^j e_1 .
\]
In each coordinate, a new digit appears every \(d\) steps; consequently, the successive weights in a given coordinate are in a ratio of \(c^d=1/A\). For each occupied coordinate, dividing by the respective final weight yields a number in a positional numeral system with base \(A\). Distinct sequences of the same length must differ in at least one of these numbers. Thus, the set \(G_t\) of such points contains \(A^t\) elements, with pairwise distances of at least \(bc^{t-1}\)-the smallest weight. With \(G_0=\{0\}\), we have \(G_{t-1}\subset G_t\) by prepending a zero.

We set \(h=c^t\) and choose \(0<2\kappa<b/c\). Let \(\varphi:\mathbb R^d\to[0,1]\) be a smooth function whose support lies within the open unit ball (with respect to the maximum norm) and for which \(\varphi(0)=1\). For \(w\in G_t\), we define the disjoint ``bumps''
\[
b_w(x)=u h^s\varphi\big((x-w)/(\kappa h)\big).
\]
Here, \(u>0\) is a small constant, independent of \(t\). For \(s=m+\alpha\), as specified in the definition of smoothness, derivatives of order \(j\le m\) are bounded by \(Cu h^{s-j}\), and the derivatives of order \(m\) have an \(\alpha\)-H\"older seminorm of at most \(Cu h^{s-m-\alpha}=Cu\). The same scaling yields \(\operatorname{Lip}(b_w)\le Cu h^{s-1}\). The constants here incorporate powers of \(1/\kappa\).

Let \(\nu_-\) and \(\nu_+\) be uniform distributions on \(E\) and \([3/4,1]^d\), respectively, and let \(Q=(\nu_-+\nu_+)/2\). For \(0\le\beta\le1\), we set
\[
P_a^0(x,\cdot)=\beta\delta_{F_a(x)}+(1-\beta)Q,\qquad V_0(x)=H/2+x_1/4.
\]
We assign the same rewards to the reference model and all alternatives for this measure:
\[
r_a(x)=V_0(x)-\gamma P_a^0V_0(x).
\]
The rewards lie within the interval \([1/4,3/4]\) and have a Lipschitz constant of at most \((1+\gamma\beta c)/4\). For \(U_0=V_0/H\), the identity \(r_a/H+\gamma P_a^0 U_0=U_0\) holds for every action. Thus, \(U_0\) is the reference value, and every action is optimal. In the alternatives considered below, the new policy \(P_a\) either increases or maintains the expected value of the first coordinate. Consequently, \(\mathcal{B} U_0\ge U_0\) holds for the new Bellman operator. Through monotonic iteration and contraction, it follows that \(\Delta=U-U_0\ge0\). Comparing this with a specific action yields the useful inequality
\[
\Delta(x)\ge\gamma(P_a-P_a^0)U_0(x)+\gamma P_a\Delta(x).
\]
The first term measures the gain at the modified location, while the second propagates this gain back to the starting point.

\subsection{Changing the map or the probability}

Let us first set \(\beta=1\). For a given action, we add the term \(b_w e_1\) to its mapping operator, with a corresponding alternative existing for each \(w\in G_t\setminus G_{t-1}\). The original first coordinate is at most \(c+(1-c)/4 < 1\). Since the mappings are contractions with a factor \(c<1\), the aforementioned bounds on the derivative and the Lipschitz constant-as well as the properties of non-expansion and smoothness-are preserved, even with a radius of one, provided that \(u\) is chosen to be sufficiently small. The support of the perturbation does not overlap with earlier points in the word associated with \(w\). At the point \(w\), the modified action yields an increase of at least \(\gamma u h^s/(4H)\) compared to \(U_0\). Tracing the word using the reference concatenations, we obtain:
\[
\Delta(0)\ge\gamma^{t+1}u h^s/(4H).
\]
We choose the largest \(t\) for which this bound exceeds the value \(2\eta\). Then, \((\gamma c^s)^t\) remains within fixed factors of \(\eta\). The first test argument yields \(\E_0\tau\ge(A^t-A^{t-1})/3\), which leads to the exponent \(\log A/(\log(1/\gamma)+(s/d)\log A)\).

Now, consider an admissible constant mass \(0<\beta<1\). We leave the mapping operators unchanged and, for a given action, replace \(Q\) with
\[
Q+b_w(x)(\nu_+-\nu_-),\qquad w\in G_t .
\] Both mixture weights remain within the interval \([1/4, 3/4]\). When tested against a function bounded by one, the ``bump'' term increases by at most a factor of two, and the absolute mean remains bounded by one. Consequently, sufficiently small values of \(u\) ensure the required bounds on the remainder terms, even with a radius of one. By coupling the atomic movements and transporting the modified probability distribution over a distance of at most one, we obtain a Wasserstein-Lipschitz constant of at most \(\beta c + (1-\beta)Cu \le 1\). Since \((\nu_+ - \nu_-)U_0 \ge 1/(8H)\), the modified action at point \(w\) yields a gain of at least \(\gamma(1-\beta)u h^s/(8H)\). For any given query, comparing this against an arbitrary reference action-leveraging the non-negativity of \(\Delta\)-leads to the relationship \(\Delta(x) \ge \gamma\beta\Delta(F_a(x))\). Thus, it follows that:
\[
\Delta(0) \ge \frac{\gamma(1-\beta)u}{8H}(\gamma\beta c^s)^t.
\]
When querying the modified action, even disclosing the component that generated the successor state results in a divergence of only \((1-\beta)\text{KL}(1/2, 1/2+b_w(x))\). This value is at most \(4u^2h^{2s}\), given that \(\text{KL}(1/2, 1/2+v) = -\frac{1}{2}\log(1-4v^2) \le 4v^2\) holds for \(|v| \le 1/4\). We choose the largest \(t\) for which the specified gain exceeds the value \(2\eta\). Summing \eqref{eq:short-test} over the \(A^t\) disjoint regions, we obtain:
\[
\E_0\tau\ge\frac{\log 2}{12u^2} A^t h^{-2s},
\qquad t=\frac{\log(1/\eta)}{\log(1/(\gamma\beta))+(s/d)\log A}+O(1).
\]
Given that \(h=A^{-t/d}\), the resulting exponent is:
\[
\frac{(1+2s/d)\log A}{\log(1/(\gamma\beta))+(s/d)\log A}.
\]
Let \(\beta=B\) for some \(B<1\). For \(B=1\), the limit inferior of \(\log N(\eta)/\log(1/\eta)\) for the mixed class dominates this expression for any fixed \(\beta<1\) sufficiently close to one; we therefore consider the supremum over these measures.

Finally, replace \(b_w\) throughout with the constant \(C_\beta\eta\), where \(C_\beta>16H/(\gamma(1-\beta))\). At zero, the direct gain exceeds \(2\eta\), while any divergence for small \(\eta\) is of the order \(O(\eta^2)\). This forces an exponent of two for any fixed admissible measure less than one. Choosing \(\beta=0\) yields the same bound for any standard total variation modulus, since the distributions are independent of the state. Considering the maximum of these two values, along with the previously determined exponent at the threshold mass \(B\), yields
\[
\max\left\{2,\frac{(1+2s/d)\log A}{g_B+(s/d)\log A}\right\}
=2+\frac{(\log A-2g_B)_+}{g_B+(s/d)\log A}.
\]
This completes the derivation of the lower bounds.

\section{What remains under Wasserstein nonexpansion alone}\label{sec:general}

The distinction between a common bound and individual smoothness is essential. Suppose a law has a density \(p_a(y\mid x)\) that is continuously differentiable in \(x\) for almost all \(y\), with a common exceptional set. If, for the entire class, \(\sup_{a,x}\int_S\|\nabla_x p_a(y\mid x)\|_1\,dy\le M\)-where \(\|\cdot\|_1\) denotes the sum of the absolute values of the coordinates-then integration along line segments yields the relationship \eqref{eq:tv} with \(\omega(u)=Mu\). But what happens if the densities are smooth, yet no common bound exists?

Let \(\Wclass_\infty\) be the set of all models in \(\Wclass\) whose transition densities are collectively \(C^\infty\)-smooth. The following comparison provides an answer and places the exact exponents from Theorem~\ref{thm:main} into the proper context. We set \(D=\min\{d,H\log_2 A\}\).

\Needspace{12\baselineskip}
\mainmark{Theorem 2}
\begin{theorem}\label{thm:general}
For \(0<\varepsilon\le1/32\) and \(\eta=\varepsilon/H\), there exists a universal constant \(C\) such that:
\begin{equation}\label{eq:general}
\frac A3\,\eta^{-D/16}\le N_{\Wclass}(\eta)
\le C A\,\eta^{-11D}.
\end{equation}
The lower bound holds for all randomized adaptive algorithms-including those with random stopping times-even for deterministic models with known affine rewards. The upper bound assumes a fixed budget. Furthermore, the following holds:
\begin{equation}\label{eq:smooth}
N_{\Wclass}(2\eta)\le N_{\Wclass_\infty}(\eta)
\le N_{\Wclass}(\eta).
\end{equation}
\end{theorem}

Thus, even under joint smoothness, the limit inferior and limit superior of the logarithmic cost ratio remain unchanged, provided that the bounds are allowed to vary across different models. To prove \eqref{eq:smooth}, let \(\Pi\) denote the projection onto the cube; let \(Z\) and \(Z'\) be two independent noise variables with smooth densities, supported on \((-1/2, 1/2)^d\). For \(\sigma = \eta/(2H)\), a query at the point \((x, a)\) is answered by performing a call and returning the following:
\[
Y \sim P_a(\Pi(x + \sigma Z), \cdot), \qquad
Y' = \sigma \mathbf{1} + (1 - 2\sigma)Y + \sigma Z',
\]
where \(\mathbf{1}\) is the vector whose components are all equal to 1. The result lies within the cube. The convolution in each variable results in a jointly smooth density. In effect, the convolution of the input variables acts upon the kernel extended by \(\Pi\), and the derivatives can be applied to the smooth densities of the noise variables. The use of shared noise variables for two inputs, combined with \eqref{eq:geometry}, demonstrates the non-expansion property-a consequence of the convexity of \(W_1\) in the context of joint mixture distributions. For a given input, the distribution changes by at most \(2\sigma\) with respect to the \(W_1\) metric, which is composed of \(\sigma/2\) at the input and \(3\sigma/2\) at the output. Due to the Lipschitz bound for \(U\) and the contraction property, the value changes by at most \(2\gamma H\sigma \le \eta\). If new noise variables are used for each query, the smoothed experiment-including the associated stopping rule-can be reproduced. This proves the first inequality in \eqref{eq:smooth}. The second inequality follows by inclusion.

\paragraph{The two regimes.}
The proof of \eqref{eq:general} can be found in Appendix~\ref{app:general}. If \(d\le H\log_2 A\), a single grid suffices. Otherwise, the planner performs a finite number of Bellman iterations directly at the origin. Conversely, each decision allows for the encoding of approximately \(\log_2 A\) binary digits into a state. The dimension limits how well the resulting locations can be distinguished from one another, while the horizon limits the number of meaningful decisions that can be made before discounting "masks" any change in value. Both constraints arise within the same class of challenging examples.

\paragraph{Why simulation depth and accuracy level are separate.}
For bounded rewards, equations (93), (99), and (105) in \citet{beck} yield an error factor \(\rho\) per level, along with a term that depends on the inverse of the accuracy:
\[
\rho=\gamma+\frac{1+\gamma A}{\sqrt m}
+\frac{\gamma(A-1)}{\rho\sqrt m},
\qquad \frac{\log(3Am)}{\log(1/\rho)} .
\]
Here, \(m\) is the sampling parameter. For the condition \(\rho<1\) to hold, the additional error must be within \(1/H\), which necessitates that \(m\) be on the order of at least \(A^2H^2\). Furthermore, we have \(\log(1/\rho)\le-\log\gamma\le 2/H\). Conversely, setting \(m=\ceil{16A^2H^2}\) results in \(\rho\le\gamma+2A/\sqrt m\le1-1/(2H)\). Optimizing this bound thus results in a complexity of order \(H\log(AH)\), which includes an additional factor of \(\log H\) for a fixed \(A\). This comparison pertains to the authors' proof; it does not provide a lower bound on the actual computational cost of their algorithm. In this case, the sampling ratios remain constant as \(H\) increases. Increasing the level of precision compensates for the accumulation of errors without altering the number of Bellman steps.

\section{When does noise help?}\label{sec:answer}

To answer the question posed in the title, we start with a deterministic transition and-independently at each step-replace it with an atomless draw with probability $1-\beta$, where $0<\beta<1$. We compare the two classes from Theorem~\ref{thm:main} at the same level of smoothness, with $\beta$ specified for the mixed class. To ensure a consistent comparison where the components remain identical throughout, we require the conditional distribution of the atomless draw to satisfy condition \eqref{eq:geometry}, as well as to possess order $s$ and a radius of one. The lower bounds derived in Section~\ref{sec:lower} already satisfy these requirements.

We set $u=(s/d)\log A$ and denote the original power (or ``goodness'') by $p=\pdet(s)$. There are two threshold values: one indicates when the power of the mixed class reaches a value of two, while the other marks the point at which it first offers an improvement over the deterministic scheme.

\begin{corollary}\label{cor:noise}
Adding noise reduces the minimax accuracy exponent if and only if
\[
p>2 \qquad\text{and}\qquad
\beta<\exp(-2u/p).
\]
The mixed class is strictly more difficult than either of its individual components if and only if
\[
A(\gamma\beta)^2>1 \qquad\text{and}\qquad
\beta>\exp(-2u/p).
\]
\end{corollary}
\begin{proof}
According to \eqref{eq:holder}, the atomless component alone possesses a uniform modulus of total variation, and the constant perturbation introduced in Section~\ref{sec:lower} results in a power of two. With \(\ell=\log(1/\beta)\) and using \(p(u+g)=\log A\), subtracting terms in \eqref{eq:powers} yields:
\[
\pmix(\beta,s)-p
=\max\left\{2-p,\frac{2u-p\ell}{u+g+\ell}\right\}.
\]
For an improvement to occur, both terms must be negative. In order to surpass both component exponents, the mixed exponent must first be greater than two, and the second term must also be positive.
\end{proof}

In the introductory example, \(p=2\), meaning that noise cannot reduce the exponent. An example where this is possible can be constructed with \(d=8\), \(A=2\), \(s=1\), and \(\gamma=2^{-1/8}\). The deterministic exponent is four. As the noise probability increases from zero, the mixed exponent begins just below five, falls below four when \(\beta<2^{-1/16}\), and reaches a value of two at \(\beta=2^{-3/8}\). For all smaller values of \(\beta\), it remains at two.

The jump at the deterministic endpoint is related to the order of the limits. For a fixed \(\beta\), the effect of replacing a mixed transition with the corresponding deterministic step in a Bellman update of \(U\) is at most \(\gamma(1-\beta)\). Due to the contraction property, the change in the normalized value is bounded by \(\gamma H(1-\beta)\). Given a specific tolerance, this may be negligible. However, for any fixed \(\beta<1\), achieving arbitrarily high accuracy in the worst-case scenario ultimately requires resolving the stochastic component. Two questions remain open. How much do the costs increase if the simulator rounds its outputs in such a way that a repeated observation no longer necessarily identifies a single atom? And what is the exact exponent, assuming only \eqref{eq:geometry}? Theorem~\ref{thm:general} determines its order of magnitude, while \eqref{eq:smooth} clarifies why the assumption of smooth densities-without a common bound-is insufficient to close the gap.

\clearpage
\appendix
\begingroup\small
\section{Proof of the uniform bounds in Theorem~\ref{thm:general}}\label{app:general}

Let \(L=\log_2 A\) and \(v=\log_2(1/\eta)\ge6\). The constants in this appendix are universal. This proof explicitly accounts for \(A\), whereas the accuracy bounds in Theorem~\ref{thm:main} assume the number of actions to be fixed.

\subsection{An implicit change in the transition}

We write the state as \((x,z)\), where \(x\in[0,1]^q\) and \(q=d-1\). Each action yields a known reward \(z\). In the reference model, \(z\) remains constant. To modify \(x\), we assign a bit string of length \(m=\floor L\) to each action, ensuring that every possible bit string is used at least once. Each action performs the \(m\) consecutive updates corresponding to its bits. We set
\[
n=\ceil{vD/16},\qquad t=\ceil{n/m}.
\]
Starting from the zero state, any sequence of \(n\) bits can be represented in \(t\) decision steps by prepending \(tm-n\) zeros.

If \(n\le q\), a bit \(e\) transforms the state \(x\) into \((e,x_1,\ldots,x_{q-1})\). The \(2^n\) endpoints are at a pairwise distance of one; we choose \(\Delta=1/2\). If \(n>q\), we use the mapping
\[
x\longmapsto ((x_q+e)/2,x_1,\ldots,x_{q-1})
\]
instead. Each time the process returns to the first coordinate-which occurs every \(q\) steps-the weight of the corresponding digit is halved. The coordinates are binary fractions with at most \(\ceil{n/q}\) digits at fixed positions. Thus, distinct bit sequences have endpoints that are separated by a distance of at least \(2^{-\lceil n/q \rceil}\). We choose \(\Delta=2^{-1-\lceil n/q \rceil}\). All updates are non-expansive. For each endpoint \(w\) and each label \(a_*\), we define an alternative in which the update of \(z\)-specifically for this label-is modified as follows:
\[
z'=\max\{z,(\Delta-\|x-w\|)_+\}.
\]
This coordinate is 1-Lipschitz continuous. Once \(w\) is reached and \(a_*\) is selected, the reward is consistently at least \(\Delta\), which corresponds to a normalized gain of at least \(\gamma^{t+1}\Delta\) relative to a value of zero.

To verify the gain, we set \(g_2=\log_2(1/\gamma)\). Based on the chord estimate for \(-\log_2(1-u)\) on the interval \([0,1/2]\), we have \(Hg_2\le2\); furthermore, \(D/q\le2\). Additionally, \(L/m\le\log_2 3\), since the ratio is less than \(1+1/m\) for \(m\ge2\). With \(t=\lceil vD/(16m) \rceil\) and \(\lceil n/q \rceil=\lceil vD/(16q) \rceil\), it follows that:
\[
\log_2\frac1{\gamma^{t+1}\Delta}\le
\begin{cases}
3+2(\log_2 3)v/16,& n\le q,\\
4+(2+2\log_2 3)v/16,& n>q .
\end{cases}
\]
For \(v\ge6\), the first bound is less than \(v-1\). In the second case, \(vD/16 > q\) holds, which implies \(v > 8\); here, too, the bound is below \(v-1\). The gain exceeds \(2\eta\).

A query specifies a single label and can, for that label, lie within at most one open ball of radius \(\Delta\). Consequently-regardless of reachability-it can distinguish at most one of the \(A2^n\) alternatives. The coupling, as described in Section~\ref{sec:lower}, results-as claimed-in an expected cost of at least \(A2^n/3\).

\subsection{A Grid in Lower Dimension}

First, we describe how to estimate the maximum of \(A\) expected values of variables taking values in the interval \([0,1]\), with an accuracy of \(\delta\in(0,1)\) and an error probability of \(\alpha\in(0,1/2]\); this requires \(O(A\delta^{-2}\log(1/\alpha))\) observations. The actions are compared in pairs, with the winner of each comparison advancing to the next round; if necessary, a participant receives a bye-analogous to the ``action elimination'' procedure \citep{elimination}. In round \(j\ge0\), new average values are calculated, using
\[
h_j=(\delta/8)(3/4)^j,\qquad
n_j=\ceil{2h_j^{-2}\log(2^{j+4}/\alpha)}
\]
observations per participant. An optimal action is marked for the purpose of the analysis, and this mark is passed on to the winner of the corresponding pair. Conditional on the outcomes of the preceding rounds, Hoeffding's inequality ensures that the two average values of a marked pair deviate from their true expected values by at most \(h_j/2\)-except with a probability of at most \(\alpha 2^{-j-2}\). In the successful case, the marked expected value loses at most \(h_j\). Since \(\sum_j h_j=\delta/2\), it suffices to estimate the final winner using new samples with an accuracy of \(\delta/2$ and an error probability of \(\alpha/2\). In each active round, there are at most \(2A/2^j\) participants. The total number of observations is obtained by summing \((8/9)^j(\log(1/\alpha)+j+1)\).

Each axis is divided into \(\ceil{2H/\eta}\) cells; values are stored at the centers of the resulting \(M=\ceil{2H/\eta}^d\) boxes. These values are extended to the entire space by mapping each point to its nearest center. Starting from zero, \(J=\ceil{H\log(4/\eta)}\) iteration steps (``sweeps'') are performed, in each of which \(f\) is estimated at every center based on the table \(f\) from the previous step. In this process, the aforementioned rule is applied to the variables \(r_a/H+\gamma f(X)\), with \(\delta=\eta/(4H)\) and \(\alpha=1/(4MJ)\). All output values lie within the interval \([0,1]\).

With a probability of at least \(3/4\), all estimates are successful. Rounding the true value introduces an additional error of at most \(\delta\) per sweep. Through contraction, the total error can be bounded from above by \(\gamma^J+2H\delta\le\eta\). Given that \(H\eta\le1/32\), we obtain \(M\le\eta^{-2d}\), \(J\le\eta^{-2}\), and \((H/\eta)^2\le\eta^{-4}\). The total computational cost (budget) is at most
\[
C A MJ (H/\eta)^2\log(4MJ)
\le C' A\eta^{-4d-8}\le C' A\eta^{-11d}.
\]
 In the event of ties, the assumption is that all sampling budgets are deterministic.

\subsection{A search when the horizon limits the exponent}

Take the known single-stage value \(f=B^0\) and set \(w_t=B^t f\). We provide explicit constants for direct simulation, employing an accuracy level \(n\) that is independent of the depth \(t\). Start with \(Y_{0,n}=Y_{t,0}=f\). For \(t,n\ge1\), estimate \(P_a w_{t-1}(x)\) using a sum of independent sample means of
\[
\begin{array}{ll}
f(X)& 4^n\ \text{samples},\\
Y_{t-1,j}(X)-Y'_{t-1,j-1}(X),\quad 1\le j\le n
&6^{n-j}\ \text{samples}.
\end{array}
\]
For each sample, a new successor \(X\) is drawn starting from \((x,a)\); furthermore, independent randomness is used for each of the two evaluations (given \(X\)). The estimated values are substituted into \eqref{eq:bell}, and the maximum is projected onto the interval \([0,1]\). This defines \(Y_{t,n}(x)\).

We assert that the uniform root mean square error for \(w_t\), as well as the number of function evaluations, are bounded by the following expressions, respectively:
\[
(6\sqrt A\,\gamma)^t2^{-n},
\qquad (10A)^t8^n .
\]
The bounds follow directly. For the induction step, set \(b_j=(6\sqrt A\,\gamma)^{t-1}2^{-j}\). Through a telescoping sum, the bias of the expected value is shown to be at most \(b_n\). Subtracting \(w_{t-1}(X)\) within a difference term results in a mean squared value of at most \(3b_j\); consequently, the variance of the sum is at most
\[
4^{-n}+\sum_{j=1}^n9b_j^2 6^{j-n}
\le b_n^2\left(1+9\sum_{l\ge0}(4/6)^l\right)=28b_n^2 .
\]
After discounting, the squared error of the maximum is bounded by the sum of the squared action errors. This establishes the claimed error bound, given that \(29<36\). Regarding the computational cost: consider the effort required for an action, divided by \((10A)^{t-1}8^n\). By accounting for one successor and two children in each difference term, the ratio can be bounded as follows:
\[
1+(2+1/8)\sum_{j=1}^n (6/8)^{n-j}<10 .
\]
Multiplying by \(A\) completes the proof by induction.

Let \(T=\ceil{\log(2/\eta)/g}-1\) and \(n=\ceil{T\log_2(6\sqrt A)}+2\). The remainder term is at most \(\gamma^{T+1}\le\eta/2\), and the mean squared error is at most \(\gamma^T/4\le\eta/4\). Applying Markov's inequality to the squared error yields a success probability of at least \(3/4\). Since \(g\ge1/H\) holds, the budget amounts to at most
\[
512(2160 A^{5/2})^T\le512\eta^{-11HL}.
\]
In fact, \(T\le H(v+1)\log 2\) holds, as does \((7/6)(\log 2)(\log_2 2160+5/2)<11\). Use the grid for \(d\le HL\) and this search procedure otherwise, or compare the two fixed budgets before making any further calls. This proves \eqref{eq:general}.

\endgroup

\clearpage
\phantomsection

\addcontentsline{toc}{section}{References}
\begingroup\small
\begin{thebibliography}{99}

\bibitem[Agarwal et~al.(2020)Agarwal, Kakade, and Yang]{agarwal}
Alekh Agarwal, Sham Kakade, and Lin~F. Yang.
\href{https://proceedings.mlr.press/v125/agarwal20b.html}{Model-based reinforcement learning with a generative model is minimax optimal}.
In \emph{Proceedings of the 33rd Conference on Learning Theory}, volume 125 of \emph{Proceedings of Machine Learning Research}, pages 67--83. PMLR, 2020.

\bibitem[Beck et~al.(2025)Beck, Jentzen, Kleinberg, and Kruse]{beck}
Christian Beck, Arnulf Jentzen, Konrad Kleinberg, and Thomas Kruse.
\href{https://doi.org/10.1007/s00245-024-10213-7}{Nonlinear {Monte Carlo} methods with polynomial runtime for {Bellman} equations of discrete time high-dimensional stochastic optimal control problems}.
\emph{Applied Mathematics \& Optimization}, 91(1):26, 2025.

\bibitem[Bellman(1957)]{bellman}
Richard Bellman.
\href{https://press.princeton.edu/books/paperback/9780691146683/dynamic-programming}{\emph{Dynamic Programming}}.
Princeton University Press, Princeton, NJ, 1957.

\bibitem[Belomestny(2026)]{bel}
Denis Belomestny.
\href{https://arxiv.org/abs/2612.24076}{The cost of solving a discounted {Bellman} equation at one state}.
arXiv:2612.24076, 2026.

\bibitem[Belomestny et~al.(2025)Belomestny, Schoenmakers, and Zorina]{mesh}
Denis Belomestny, John Schoenmakers, and Veronika Zorina.
\href{https://doi.org/10.1016/j.jco.2025.101932}{Weighted mesh algorithms for general {Markov} decision processes: Convergence and tractability}.
\emph{Journal of Complexity}, 88:101932, 2025.

\bibitem[Bubeck and Munos(2010)]{olop}
S{\'e}bastien Bubeck and R{\'e}mi Munos.
\href{https://www.learningtheory.org/colt2010/papers/14Bubeck.pdf}{Open loop optimistic planning}.
In \emph{Proceedings of the 23rd Conference on Learning Theory}, pages 477--489, 2010.

\bibitem[Chow and Tsitsiklis(1991)]{chow}
Chee-Seng Chow and John~N. Tsitsiklis.
\href{https://doi.org/10.1109/9.133184}{An optimal one-way multigrid algorithm for discrete-time stochastic control}.
\emph{IEEE Transactions on Automatic Control}, 36(8):898--914, 1991.

\bibitem[Even-Dar et~al.(2006)Even-Dar, Mannor, and Mansour]{elimination}
Eyal Even-Dar, Shie Mannor, and Yishay Mansour.
\href{https://jmlr.org/papers/v7/evendar06a.html}{Action elimination and stopping conditions for the multi-armed bandit and reinforcement learning problems}.
\emph{Journal of Machine Learning Research}, 7(39):1079--1105, 2006.

\bibitem[Gheshlaghi~Azar et~al.(2013)Gheshlaghi~Azar, Munos, and Kappen]{azar}
Mohammad Gheshlaghi~Azar, R{\'e}mi Munos, and Hilbert~J. Kappen.
\href{https://doi.org/10.1007/s10994-013-5368-1}{Minimax {PAC} bounds on the sample complexity of reinforcement learning with a generative model}.
\emph{Machine Learning}, 91(3):325--349, 2013.

\bibitem[Grill et~al.(2016)Grill, Valko, and Munos]{grill}
Jean-Bastien Grill, Michal Valko, and R{\'e}mi Munos.
\href{https://proceedings.neurips.cc/paper/2016/hash/7b4773c039d539af17c883eb9283dd14-Abstract.html}{Blazing the trails before beating the path: Sample-efficient {Monte-Carlo} planning}.
In \emph{Advances in Neural Information Processing Systems}, volume~29, pages 4680--4688. Curran Associates, Inc., 2016.

\bibitem[Hoeffding(1963)]{hoeffding}
Wassily Hoeffding.
\href{https://doi.org/10.1080/01621459.1963.10500830}{Probability inequalities for sums of bounded random variables}.
\emph{Journal of the American Statistical Association}, 58(301):13--30, 1963.

\bibitem[Kaufmann et~al.(2016)Kaufmann, Capp{\'e}, and Garivier]{kaufmann}
Emilie Kaufmann, Olivier Capp{\'e}, and Aur{\'e}lien Garivier.
\href{https://jmlr.org/papers/v17/kaufman16a.html}{On the complexity of best-arm identification in multi-armed bandit models}.
\emph{Journal of Machine Learning Research}, 17:1--42, 2016.

\bibitem[Kearns et~al.(2002)Kearns, Mansour, and Ng]{kearns}
Michael Kearns, Yishay Mansour, and Andrew~Y. Ng.
\href{https://doi.org/10.1023/A:1017932429737}{A sparse sampling algorithm for near-optimal planning in large {Markov} decision processes}.
\emph{Machine Learning}, 49(2--3):193--208, 2002.

\bibitem[Li et~al.(2020)Li, Wei, Chi, Gu, and Chen]{li}
Gen Li, Yuting Wei, Yuejie Chi, Yuantao Gu, and Yuxin Chen.
\href{https://proceedings.neurips.cc/paper/2020/hash/96ea64f3a1aa2fd00c72faacf0cb8ac9-Abstract.html}{Breaking the sample size barrier in model-based reinforcement learning with a generative model}.
In \emph{Advances in Neural Information Processing Systems}, volume~33, pages 12861--12872. Curran Associates, Inc., 2020.

\bibitem[Maran et~al.(2024)Maran, Metelli, Papini, and Restelli]{maran}
Davide Maran, Alberto~Maria Metelli, Matteo Papini, and Marcello Restelli.
\href{https://proceedings.mlr.press/v247/maran24a.html}{Projection by convolution: Optimal sample complexity for reinforcement learning in continuous-space {MDPs}}.
In \emph{Proceedings of the 37th Conference on Learning Theory}, volume 247 of \emph{Proceedings of Machine Learning Research}, pages 3743--3774. PMLR, 2024.

\bibitem[Sidford et~al.(2018)Sidford, Wang, Wu, Yang, and Ye]{sidford}
Aaron Sidford, Mengdi Wang, Xian Wu, Lin Yang, and Yinyu Ye.
\href{https://proceedings.neurips.cc/paper/2018/hash/bb03e43ffe34eeb242a2ee4a4f125e56-Abstract.html}{Near-optimal time and sample complexities for solving {Markov} decision processes with a generative model}.
In \emph{Advances in Neural Information Processing Systems}, volume~31, pages 5192--5202. Curran Associates, Inc., 2018.

\bibitem[Zurek and Chen(2025)]{zurek25}
Matthew Zurek and Yudong Chen.
\href{https://proceedings.mlr.press/v272/zurek25a.html}{The plug-in approach for average-reward and discounted {MDPs}: Optimal sample complexity analysis}.
In \emph{Proceedings of the 36th International Conference on Algorithmic Learning Theory}, volume 272 of \emph{Proceedings of Machine Learning Research}, pages 1386--1387. PMLR, 2025.
\end{thebibliography}
\endgroup
\end{document}